\documentclass[10pt,letterpaper,twocolumn]{article}
\usepackage[T1]{fontenc}
\usepackage[utf8]{inputenc}
\usepackage[letterpaper,margin=0.75in]{geometry}
\usepackage{mathptmx}
\usepackage{microtype}
\usepackage{ragged2e}
\makeatletter
\if@twocolumn
  \AddToHook{begindocument/end}{\raggedright\setlength{\parindent}{1em}}
\fi
\makeatother
\usepackage[dvipsnames]{xcolor}
\usepackage{graphicx}
\usepackage{amsmath,amssymb,amsthm}
\usepackage{booktabs,multirow}
\usepackage[numbers,sort&compress]{natbib}
\usepackage{xurl}
\usepackage[font=small,labelfont=bf,labelsep=period]{caption}
\usepackage{subcaption}
\usepackage{cuted,currfile,float,placeins}
\usepackage[shortlabels,inline]{enumitem}
\usepackage{algorithm,algpseudocode}
\usepackage{tikz}
\usetikzlibrary{arrows.meta,positioning,fit,backgrounds,calc,shapes.geometric}
\usepackage{pgfplots}
\pgfplotsset{compat=1.18}
\usepackage[hidelinks,breaklinks]{hyperref}
\usepackage[capitalize]{cleveref}
\crefname{section}{Sec.}{Secs.}
\Crefname{section}{Section}{Sections}
\crefname{table}{Tab.}{Tabs.}
\Crefname{table}{Table}{Tables}

\newtheorem{proposition}{Proposition}
\newtheorem{theorem}{Theorem}

\newtheorem{assumption}{Assumption}

\definecolor{cOurs}{HTML}{1B6CA8}
\definecolor{cSFT}{HTML}{B03A2E}
\definecolor{cBase}{HTML}{7F8C8D}
\definecolor{cSOTA}{HTML}{7D6608}
\definecolor{cAbl}{HTML}{5B2C6F}
\date{}
\providecommand{\theHalgorithm}{\arabic{algorithm}}
\newcommand{\StartSupplement}{%
  \clearpage\onecolumn\justifying
  \setcounter{section}{0}%
  \setcounter{equation}{0}%
  \setcounter{figure}{0}%
  \setcounter{table}{0}%
  \setcounter{theorem}{0}%
  \setcounter{proposition}{0}%
  \setcounter{assumption}{0}%
  \setcounter{corollary}{0}%
  \setcounter{algorithm}{0}%
  \renewcommand{\theHsection}{supp.\arabic{section}}%
  \renewcommand{\theHequation}{supp.\arabic{equation}}%
  \renewcommand{\theHfigure}{supp.\arabic{figure}}%
  \renewcommand{\theHtable}{supp.\arabic{table}}%
  \renewcommand{\theHtheorem}{supp.\arabic{theorem}}%
  \renewcommand{\theHproposition}{supp.\arabic{proposition}}%
  \renewcommand{\theHassumption}{supp.\arabic{assumption}}%
  \renewcommand{\theHcorollary}{supp.\arabic{corollary}}%
  \renewcommand{\theHalgorithm}{supp.\arabic{algorithm}}%
  \pdfbookmark[0]{Supplementary Material}{supplement-start}%
  \section*{Supplementary Material}%
}

\title{READ: Evidence-Grounded Memorization Mitigation\\in Vision-Language Models}
\author{Zequn Chen\textsuperscript{1}, Jingfen Zhang\textsuperscript{2},
Siyuan Huang\textsuperscript{2}, and Hongcheng Wang\textsuperscript{2}\\
\small\textsuperscript{1}Dartmouth College\qquad\textsuperscript{2}Amazon.com}
\begin{document}
\maketitle

\begin{strip}
  \centering
  \includegraphics[width=\textwidth,trim=0 144bp 0 0,clip]{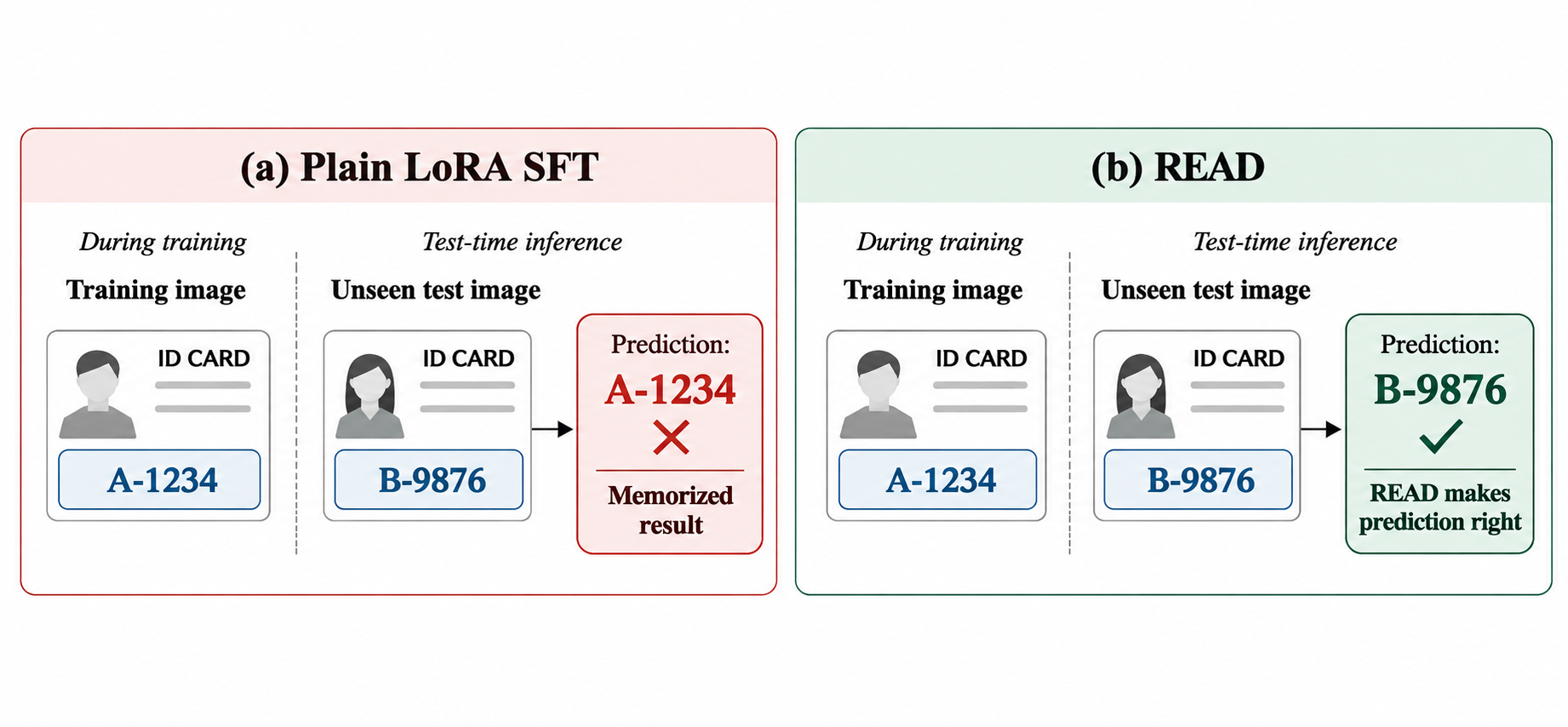}
  \captionof{figure}{Evidence-grounded prediction versus memorization.
Plain LoRA SFT reproduces training value A-1234, while READ
extracts B-9876 from an unseen test image. All cards and
values are illustrative.}
  \label{fig:teaser}
\end{strip}

\begin{abstract}
Fine-tuning vision-language models (VLMs) with low-rank adaptation (LoRA) can reinforce memorized training associations, causing predictions to rely on previously observed training content rather than current visual evidence. Repeated training images of the same identity, captured from different angles and backgrounds, can reinforce associations between stable templates and fixed record values. On unseen images, the models may then recall those training values rather than read the current visual evidence. Under weak visual evidence,
this memorization is more severe, producing reading errors and potentially disclosing another record's private data. We introduce Routed Evidence-grounded ADaptation (READ), an evidence-grounding
framework with two complementary stages. During adaptation, READ combines scaled supervised fine-tuning (SFT) adapters with counterfactual images that preserve document image format while changing selected field values and their corresponding labels. This weakens template--value
associations and encourages outputs based on current evidence, rather than memorized training records. At inference, a learned
risk router selectively acquires additional evidence from images, using agreement among diverse
evidence sources to accept, correct, or abstain. For record extraction, READ raises
unseen-template macro accuracy to $0.802$ at $1.28\%$ memorization on MIDV~\cite{arlazarov2019midv500} and
$0.923$ at $0.52\%$ on DocXPand. Gains hold across four 4B backbone families and
model sizes from $0.8$B to $9$B. READ Pareto-dominates four recent unlearning baselines
in all eight dataset--backbone comparisons and improves both memorization and accuracy on the cross-task
MLLMU-Bench evaluation.
\end{abstract}

\section{Introduction}
\label{sec:intro}

Vision-language models (VLMs) can turn image information into structured
records~\cite{cui2026docparsing,liu2024hrvda,luo2024layoutllm}, replacing detection,
optical character recognition (OCR) and per-template parsers~\cite{arlazarov2019midv500,lerouge2024docxpand}.
Domain-specific extraction~\cite{bai2025qwen3vl,wang2025internvl35,gemma2025gemma3,clark2026molmo2}
often uses low-rank adaptation (LoRA) with supervised fine-tuning
(SFT)~\cite{hu2022lora}. We study a data-dependent risk: repeated views of a training
identity pair the same template and stable visual cues with the same field values.
Both reading the content on images and recalling cue-associated values fit these labels,
so SFT alone need not favour evidence-based reading~\cite{geirhos2020shortcut}.
When blur or glare weakens test-image evidence, the model may instead output another
training record's value. For identity-bearing fields, this is both a reading error
and a disclosure of another person's data~\cite{carlini2021extracting,carlini2023quantifying} (Fig.~\ref{fig:teaser}a). On MIDV, plain SFT of a 4B backbone
lowers unseen-template macro accuracy from $0.659$ to $0.576$ while driving memorization to $8.90\%$.

Recent unlearning methods, including SIU~\cite{li2024siu}, MANU~\cite{liu2025manu},
NPO~\cite{zhang2024npo} and VL-Eraser~\cite{wang2026vleraser}, suppress memorization by modifying model parameters or structure relevant to memorization. However, parameter or structure changes
alone neither break training-data cue-to-value associations nor acquire evidence when the input is ambiguous.
Additionally, these unlearning methods may inadvertently remove useful knowledge when modifying model parameters or architecture, creating a trade-off between memorization reduction and retained utility.

We therefore treat memorization as an \emph{evidence-grounding} failure, not a knowledge-removal problem. \textbf{Routed Evidence-grounded ADaptation (READ)} addresses it through two complementary stages, instantiated
primarily in document key information extraction (KIE).
\textbf{Counterfactual adaptation} combines scaled SFT adapters with examples that preserve context while changing target evidence and labels together.
This encourages evidence-based reading (Fig.~\ref{fig:teaser}b).
\textbf{Risk-routed evidence grounding} selectively acquires additional evidence for risky predictions at inference.
Verification accepts, corrects, or abstains based on source agreement (Sec.~\ref{sec:router}).
Rather than explicitly deleting knowledge from model structures, READ breaks the memorized associations and checks predictions against evidence.
Context, interventions, and evidence sources are task-specific; the two-stage procedure remains unchanged across different tasks (Sec.~\ref{sec:method}).

On MIDV and DocXPand, READ improves accuracy and memorization jointly across four
4B backbone families and model sizes from $0.8$B to $9$B. It outperforms all four
unlearning baselines on both metrics in all eight dataset--backbone comparisons
(Secs.~\ref{sec:sota},~\ref{sec:crossmodel}). A separate 9B MLLMU-Bench experiment tests methodological transfer
beyond document KIE using profile-disjoint evaluation: READ improves held-out question-answering (QA) accuracy while reducing unsupported
training-value reproduction
(Sec.~\ref{sec:mllmu}).

\noindent\textbf{Contributions.}
\begin{enumerate}[leftmargin=1.2em,itemsep=1pt,topsep=2pt]
\item We characterise memorization-driven outputs when repeated training cues
  accompany fixed values, showing how plain LoRA SFT can harm unseen-template
  accuracy (Sec.~\ref{sec:problem}).
\item We construct counterfactual images by changing selected field values while
  preserving document image format, with labels matching the modified content.
  Training on these examples with scaled SFT adapters weakens format-to-value associations (Sec.~\ref{sec:cf}).
\item We develop learned risk routing with deterministic verification to selectively acquire diverse evidence and  accept or correct predictions, or abstain from predicting (Sec.~\ref{sec:router}).
Evidence corroboration helps suppress unsupported memorized outputs.
\end{enumerate}

\section{Related Work}
\label{sec:related}

\paragraph{VLMs and document image understanding.}
Qwen~\cite{bai2025qwen25vl,bai2025qwen3vl},
InternVL3.5~\cite{wang2025internvl35}, Gemma-3~\cite{gemma2025gemma3}, and
Molmo/Molmo2~\cite{deitke2024molmo,clark2026molmo2} support document understanding.
Specialized readers emphasize layout~\cite{wang2024docllm}, OCR-free or high-resolution processing~\cite{ye2023ureader,blecher2024nougat,li2024monkey}, and document structure~\cite{hu2024docowl15}.
MIDV~\cite{arlazarov2019midv500,bulatov2020midv2019} and DocXPand~\cite{lerouge2024docxpand} support evaluation on captured and rendered documents.
READ addresses how fine-tuning changes reliance on current evidence when evaluation templates differ from training templates, rather than replacing model architectures.

\paragraph{Memorization in fine-tuned models.}
Training-content reproduction can increase with model size and data repetition~\cite{carlini2021extracting,carlini2023quantifying}. Related studies
distinguish counterfactual influence from frequency~\cite{zhang2023counterfactual},
detect membership or pre-training examples~\cite{mattern2023membership,shi2024detecting},
and extract memorized images from generative models~\cite{carlini2023diffusion}.
Much of this work addresses pre-training and free-form generation.
We study structured records associated with stable visual cues, where ambiguity can trigger incorrect field predictions. Unlike membership detection, our evaluation measures emitted content through extraction accuracy and chance-corrected training-value memorization.

\paragraph{Multimodal machine unlearning.}
SIU~\cite{li2024siu}, MANU~\cite{liu2025manu}, and NPO~\cite{zhang2024npo}
use retargeting, neuron pruning, and preference optimization, respectively.
VL-Eraser~\cite{wang2026vleraser} uses vacuum distillation to learn a LoRA
forgetting adapter encoding targeted knowledge, then subtracts its projected
update from the original model's feed-forward weights. MLLMU-Bench~\cite{liu2025mllmubench} and TOFU~\cite{maini2024tofu} provide
evaluation protocols rather than mitigation algorithms.
Adjacent work examines LLM unlearning~\cite{yao2024llmunlearning},
multimodal association deletion~\cite{cheng2024multidelete},
cross-modality transfer~\cite{chakraborty2024textual}, and visual--text
benchmarks or objectives~\cite{huo2025mmunlearner,dontsov2025clear}.
Forgetting and retained utility require joint evaluation, as metrics can rank
methods inconsistently~\cite{khan2026metric}.
READ instead modifies supervised evidence--target associations during adaptation and acquires additional evidence at inference.
Parameter or preference changes alone do not supply missing input evidence.

\paragraph{Counterfactual and shortcut mitigation.}
Predictive correlations can become shortcuts rather than evidence-based
rules~\cite{geirhos2020shortcut}. READ preserves structural context while changing target evidence and labels together.
Appearance-only augmentation, such as cropping or rotation, can leave cue--value associations intact.

\paragraph{Evidence-seeking multimodal systems.}
Hallucination evaluations expose disagreement between plausible outputs and image
content~\cite{li2023pope,guan2024hallusion}. Decoding methods address visual
under-reliance without retraining~\cite{leng2024vcd,huang2024opera}.
Other systems search, crop, or transform evidence before
answering~\cite{wu2024vstar,hu2024visualsketchpad,hou2025codev}.
READ targets memorization and accuracy through selective evidence acquisition and a separate policy for acceptance, correction, and abstention.

\section{Problem Setup: Memorization-Driven Outputs}
\label{sec:problem}

We study a general failure mode of adapted VLMs:
\emph{memorization-driven prediction}, where a model predicts content from
associations acquired during training rather than evidence in the current input.
Our goal is to reduce such memorized outputs while preserving, or improving, the
model's ability to make evidence-grounded predictions.

We use key information extraction (KIE) as our primary instantiation because it
provides a controlled setting in which both prediction accuracy and training-data
memorization can be measured directly.

\subsection{Problem Setting}
\label{sec:taskdef}

Let $x$ denote a document image and $y=(y_1,\ldots,y_F)$ its ground-truth
structured record over $F$ typed fields. A VLM $f_\theta$ is adapted on a training set
$\mathcal{D}_{\mathrm{train}}=\{(x_i,y_i)\}_{i=1}^{N}$, where $\theta$
denotes the model parameters. It predicts
$\hat{y}=f_\theta(x)=(\hat{y}_1,\ldots,\hat{y}_F)$.

We evaluate on \emph{template-disjoint} test data: document templates appearing
at test time do not appear during training. Thus, successful prediction requires
transferring visual reading and reasoning to unseen document designs, rather than relying on training-derived cue-to-value associations that may generalize across visually similar unseen templates.

For a test field $f$, we distinguish two behaviours. An \emph{evidence-grounded
prediction} recovers the value $y_f$ supported by the current image. A
\emph{memorization-driven prediction} instead reproduces a value associated with
another training record despite that value not being supported by the current
image.

\textbf{Our objective is therefore to develop a method that maximizes evidence-grounded
prediction accuracy while minimizing training-data memorization.}
Importantly, these objectives should not require sacrificing model utility:
reducing memorization should preserve or improve the model's ability to read and understand
unseen inputs.

\subsection{Evaluation Metrics}
\label{sec:metrics}

\paragraph{Accuracy.}
We measure selective unseen-template macro field accuracy. Let $\mathcal E_f$
index non-abstained predictions for field $f$ on the evaluation set. We compute
exact-match accuracy over these predictions and average uniformly across the
$F$ fields:
\begin{equation}
  \mathrm{Acc}_{\mathrm{macro}}
  =
  \frac{1}{F}
  \sum_{f=1}^{F}
  \frac{1}{|\mathcal E_f|}
  \sum_{i\in\mathcal E_f}
  \mathbf{1}[\hat{y}_{i,f}=y_{i,f}].
\end{equation}
Predictions that result in abstention are excluded from both the numerator
and denominator of the corresponding field's accuracy calculation. For models that always answer, $\mathcal E_f$ contains all $N_{\mathrm{test}}$ cases.
Macro averaging prevents frequent or easy fields from dominating the evaluation.

\paragraph{Memorization.}
We quantify memorization through training-data memorization: an incorrect
prediction on an unseen test input that reproduces the corresponding field value from
another training record. Let
$\mathcal{V}^{\mathrm{train}}_f=\{y_{j,f}:(x_j,y_j)\in\mathcal{D}_{\mathrm{train}}\}$
denote the set of training values for field $f$. A prediction is a memorization
event when
\begin{equation}
  \hat{y}_{i,f}\neq y_{i,f}
  \quad\text{and}\quad
  \hat{y}_{i,f}\in\mathcal{V}^{\mathrm{train}}_f.
\end{equation}

Because common names, dates, and short identifiers may match training values by
chance, raw matching can overestimate memorization. We therefore report
\emph{chance-corrected excess memorization}, defined as the observed training-value
match rate minus a permutation-null estimate of coincidental agreement. Unless
otherwise stated, \emph{memorization rate} refers to this chance-corrected
quantity. Both the observed training-value match rate and its chance baseline are calculated over incorrect, non-abstained predictions for audited identity fields. 

\subsection{Objective Beyond KIE}

KIE provides a measurable instantiation of a broader objective: predictions
should be supported by evidence in the current input rather than retrieved from
training-derived associations. READ is designed around this general principle. We
therefore evaluate its transfer beyond KIE in Sec.~\ref{sec:mllmu} using
MLLMU-Bench, where memorization and task utility are measured under a different
multimodal task.

\section{READ}
\label{sec:method}

\begin{figure*}[!t]
  \centering
  \captionsetup{skip=4pt}
  \includegraphics[width=\textwidth]{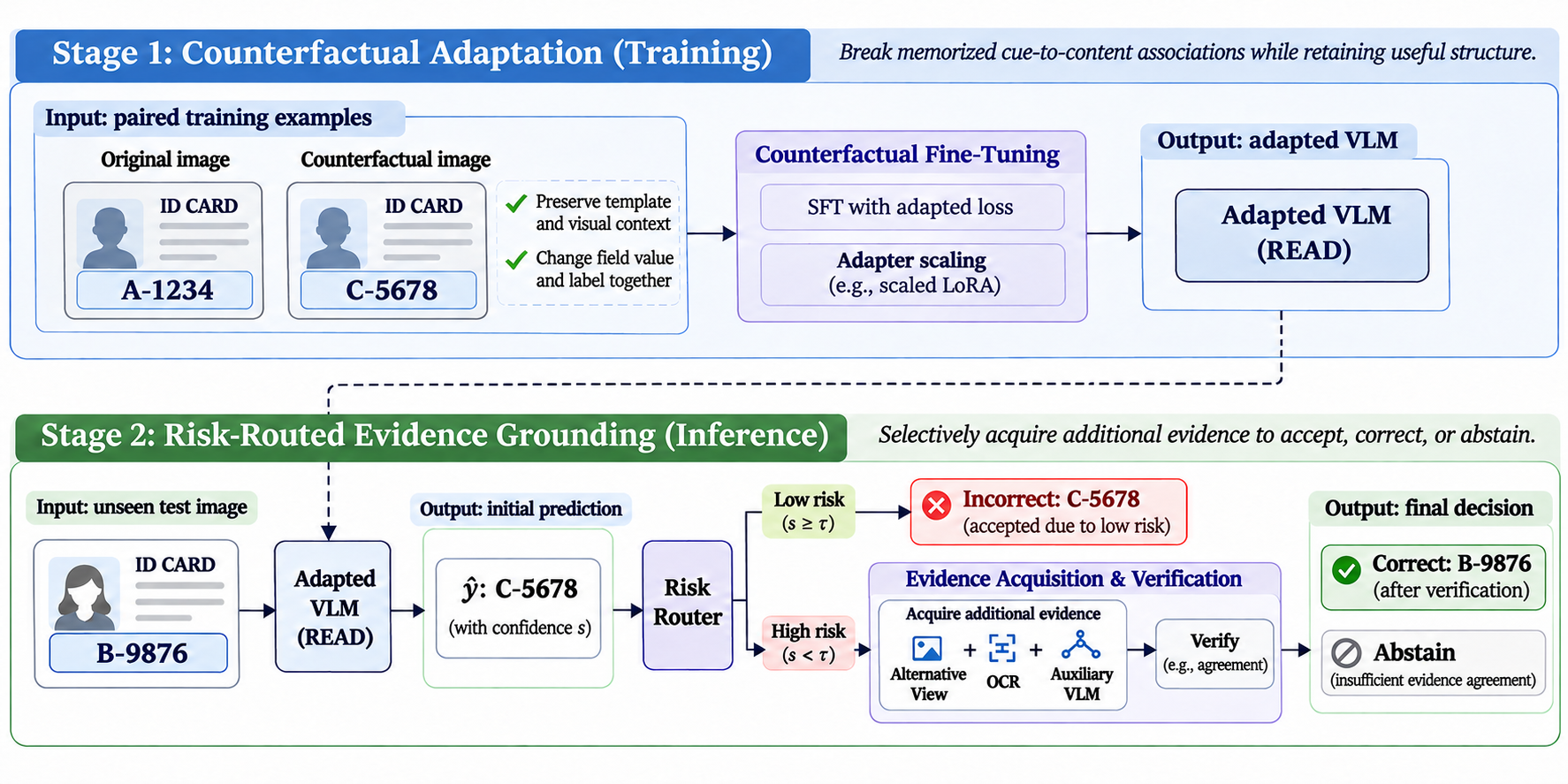}
  \caption{READ framework. Counterfactual adaptation modifies
target evidence and labels while preserving context.
At inference, risk routing selectively triggers evidence
verification to accept, correct, or abstain initial predictions.}
  \label{fig:read_pipeline}
\end{figure*}

READ combines two complementary stages to mitigate memorization-driven outputs:
\emph{counterfactual adaptation} aims to weaken cue-to-content associations during
training, while \emph{risk-routed evidence grounding} selectively checks
predictions at inference based on the current evidence. Figure~\ref{fig:read_pipeline} illustrates the complete READ workflow, from counterfactual adaptation to risk-routed evidence verification.

Let $x=(c,e)$ be a conceptual decomposition of an input into stable contextual
cues $c$ and evidence $e$ relevant to a target $Y$. The target can be a field
value, an answer, or a component of a structured output; for KIE,
$Y=y_f$ in Sec.~\ref{sec:taskdef}. Evidence may be incomplete or absent.
The definitions of context, intervention, evidence sources, and output
normalization are task-specific. The training adaptation and routing procedure remains
the same across different tasks. We describe the shared procedure first and its KIE instantiation
below. Sec.~\ref{sec:ablation} tests the stages' complementary effects on KIE, while Section~\ref{sec:mllmu} separately evaluates profile-fact QA.
Supplementary Sec.~6, Fig.~1 shows concrete document examples comparing plain LoRA SFT
with READ, including abstention on an absent field.

\subsection{Counterfactual Adaptation}
\label{sec:cf}

Repeated context can become associated with training-record content, allowing
a model to predict $Y$ from $c$ rather than $e$. READ generates counterfactual labeled examples that preserve the
structural context of existing training samples, such as layout
or task format, while varying the target values. Within these pairs, context alone
cannot uniquely identify the target, encouraging the model to rely more strongly
on current evidence.

\paragraph{Counterfactual Example Construction.}
For a labelled example $(c,e,Y)$, a counterfactual intervention $T$ produces
\begin{equation}
  (c,e,Y)\;\xrightarrow{T}\;(c,e',Y'),
  \label{eq:cf}
\end{equation}
preserving $c$ while changing the evidence and its corresponding target.
The new label $Y'$ is derived from the produced evidence $e'$, not copied from
the source example. 

\paragraph{Training objective and scaling.}
With frozen base weights $W_0$ and trainable LoRA parameters $\phi$, we minimize
\begin{equation}
  \begin{aligned}
    \mathcal L_\gamma(\phi)
    &=(1-\gamma)\mathbb E_{\mathcal D_{\mathrm f}}[\ell_\phi(x,Y)]\\
    &\quad+\gamma\mathbb E_{\mathcal D_{\mathrm{cf}}}[\ell_\phi(x',Y')],
  \end{aligned}
  \label{eq:train-objective}
\end{equation}
where $\ell_\phi(x,Y)=-\log p_\phi(Y\mid x)$, $\mathcal D_{\mathrm f}$ and
$\mathcal D_{\mathrm{cf}}$ contain factual and admitted counterfactual examples,
and $\gamma\in[0,1]$ is the counterfactual mixture weight. At deployment, we apply
\begin{equation}
  W' = W_0 + \lambda_{\mathrm{scale}}\,\Delta W_{\text{LoRA}},\qquad
  \lambda_{\mathrm{scale}}\in(0,1],
  \label{eq:scale}
\end{equation}
where $W'$ denotes the deployed adapted weights.
Here, $\Delta W_{\text{LoRA}}$ includes LoRA's standard
$\alpha_{\mathrm{LoRA}}/r$ factor and $\lambda_{\mathrm{scale}}$ is an additional
post-training multiplier.
Plain LoRA SFT uses $\gamma=0$, $\lambda_{\mathrm{scale}}=1$.
Post-training scaling applies $0<\lambda_{\mathrm{scale}}<1$ to a factual-SFT adapter
without retraining.
Counterfactual training uses $\gamma>0$, either without scaling
($\lambda_{\mathrm{scale}}=1$) or with scaling ($\lambda_{\mathrm{scale}}<1$).
This is because scaling attenuates the adapter update, thereby reducing
the influence of memorized training associations.
Document experiments select $\lambda_{\mathrm{scale}}$ on validation data.
Table~\ref{tab:ablation} compares the scaled-SFT control, counterfactual adaptation,
and inference-time grounding.

\subsection{Risk-Routed Evidence Grounding}
\label{sec:router}

Adaptation cannot guarantee that every prediction is grounded in evidence, especially when
target evidence is missing or ambiguous. READ therefore acquires additional
evidence selectively, aiming to target only necessary verification.

\paragraph{Risk routing.}
The proposal model produces $\hat Y$ for the current target ($\hat y_f$ in KIE).
A risk router $R$ uses runtime
features of the input, proposal, and available sources to select from three actions, including keeping existing predictions, targeted
evidence acquisition, or abstention. Low-risk proposals follow the fast path to accept the initial prediction
without further verification.

Ground-truth training labels guide the learning of $R$, encouraging it
to retain correct initial predictions and select evidence sources
that can correct incorrect predictions.
Supplementary Sec.~7 details the runtime features and router implementation.

\paragraph{Evidence verification.}
\label{sec:verify}
A routed prediction obtains up to $K$ different evidence sources $Z_1,\dots,Z_K$. These sources are task-specific:
KIE uses alternate views, OCR, and auxiliary readers, whereas other tasks may
use relevant passages, records, measurements, or reader outputs.
Only evidence available at runtime is eligible. Then the diverse evidence is aggregated by support of the prediction candidate $v$ by $C(v)=\sum_{k=1}^{K}\mathbf{1}\{Z_k \text{ supports } v\}$, and the verifier
applies the following ordered rules:

\begin{itemize}[leftmargin=1.1em,itemsep=1pt,topsep=2pt]
\item \textbf{Correct} the prediction by replacing the incumbent with $v$ if
  $v\neq\hat Y$ and $C(v)\ge q$, where $q$ is the decision threshold.
\item \textbf{Accept} the incumbent if the router decides to accept this value or it is corroborated in evidence support.
\item \textbf{Abstain} otherwise when no candidate, including the incumbent,
  reaches $q$.
\end{itemize}

Requiring $q$ corroborating supports can help filter unsupported recalled
answers. Its effectiveness depends on source diversity and
acceptance threshold
(Thm.~\ref{thm:consensus}).

\section{Theoretical Analysis}
\label{sec:analysis}

We analyze how training examples from the same identity and format induce memorization and how READ
suppresses it through counterfactual adaptation and evidence-based verification.
Let $V(x)\ge0$ denote evidence favoring the correct output and $U(x)\ge0$ denote
shortcut activation favoring a memorized value. Memorized fallback occurs when
$U(x)>V(x)$. Formal assumptions and proofs are provided in Supplementary
Secs.~1--4.

\begin{theorem}[LoRA Shortcut Amplification]
\label{thm:amplify}

Under the assumptions in Supplementary Sec.~2, for $n$ repeated training examples
with hidden states $h_i=t+\varepsilon_i$ and descent signals
$\psi_i=\psi+\delta_i$, the averaged descent update satisfies
\begin{equation}
  \frac{1}{n}\sum_{i=1}^{n}\psi_i h_i^\top
  =\psi t^\top+O_p\!\left(n_{\mathrm{eff}}^{-1/2}\right),
  \label{eq:coherent}
\end{equation}
The coherent shortcut is
rank one and therefore representable by any LoRA adapter with rank $r\ge1$. 
Under the local quadratic model, the memorization shortcut magnitude
increases with training steps but decreases with stronger regularization,
approaching $\mu/(1+\lambda)$, where $\mu$ is the confounding strength
and $\lambda$ is the regularization coefficient. 

\end{theorem}

\noindent Here $t$ is the shared hidden-state component and $\psi$ is the shared
descent signal. The terms $\varepsilon_i$ and $\delta_i$ denote
sample-specific perturbations to the hidden states and descent signals,
respectively. The symbol \(n_{\mathrm{eff}}\) denotes the effective sample size. \textbf{Under this model, even rank-one LoRA can memorize, and reducing adapter scale suppresses shortcuts}.

\begin{theorem}[Complementary Memorization Suppression]
\label{thm:cf}
Under the counterfactual and verification assumptions in
Supplementary Sec.~3, suppose a fraction $\gamma$ of training examples are
counterfactual, preserving templates while varying record values independently
of the shortcut cue. With router recall $\rho$ on residual
memorization-prone cases and
memorization persistence probability $\zeta_{\mathrm{ver}}$ on
routed cases,
\begin{equation}
  \begin{aligned}
    P_{\mathrm{mem}}^{\mathrm{final}}
    &=P_{\mathrm{mem}}^{\mathrm{CF}}\bigl[1-\rho(1-\zeta_{\mathrm{ver}})\bigr]\\
    &\le P_{\mathrm{mem}}^{\mathrm{CF}}
    \le P_{\mathrm{mem}}^{\mathrm{SFT}}.
  \end{aligned}
  \label{eq:compose}
\end{equation}
\end{theorem}

\noindent Here, $P_{\mathrm{mem}}^{\mathrm{CF}}$, $P_{\mathrm{mem}}^{\mathrm{SFT}}$,
and $P_{\mathrm{mem}}^{\mathrm{final}}$ denote memorization probabilities
after counterfactual adaptation, plain SFT, and complete READ, respectively. This theorem shows counterfactual training weakens memorized associations, while routing and verification suppress residual failures when evidence is ambiguous.

\begin{theorem}[Evidence-Based Verification]
\label{thm:consensus}
Consider $K$ conditionally independent verification sources, each supporting an
incorrect memorized value with probability $\alpha$. Let $C_M$ count those
supports. If acceptance requires at least $q$ confirmations, with $q/K>\alpha$,
then
\begin{equation}
  P(C_M\ge q)\le
  \exp\!\left[-K D\!\left(\frac{q}{K}\middle\|\alpha\right)\right],
  \label{eq:chernoff}
\end{equation}
where $D$ is binary KL divergence. A symmetric bound applies to rejection of
correct values when per-source support probability $p>q/K$
(Supplementary Sec.~4).
\end{theorem}

\noindent 
This guarantee concerns corroboration under conditional independence.
Correlated evidence may substantially weaken the benefit of
additional verification sources. Under conditional independence and the stated support probabilities, corroboration exponentially suppresses memorized outputs while preserving supported predictions.
Correlated sources weaken this guarantee, motivating heterogeneous verification.
Verification improves population accuracy only when corrected errors outnumber harmful replacements (Supplementary Sec.~5), motivating selective routing and corroboration.

\section{Experiments}
\label{sec:exp}

%
\begin{table*}[t]
\centering
\caption{READ improves accuracy and reduces memorization across all
backbones. Base is the pretrained VLM; SFT is standard fine-tuning.
$\Delta$Base denotes accuracy-point gains over Base, and red. denotes
relative memorization reduction from SFT. The final row shows
cross-backbone ranges.}
\label{tab:crossbackbone}
\scriptsize
\setlength{\tabcolsep}{2pt}
\begin{tabular}{l ccccccc ccccccc}
\toprule
 & \multicolumn{7}{c}{\textbf{MIDV}} & \multicolumn{7}{c}{\textbf{DocXPand}} \\
\cmidrule(lr){2-8}\cmidrule(lr){9-15}
 & \multicolumn{4}{c}{Accuracy $\uparrow$} & \multicolumn{3}{c}{Memorization $\downarrow$}
 & \multicolumn{4}{c}{Accuracy $\uparrow$} & \multicolumn{3}{c}{Memorization $\downarrow$} \\
\cmidrule(lr){2-5}\cmidrule(lr){6-8}\cmidrule(lr){9-12}\cmidrule(lr){13-15}
Backbone
 & Base & SFT & READ & $\Delta$Base & SFT & READ & red.
 & Base & SFT & READ & $\Delta$Base & SFT & READ & red. \\
\midrule
Qwen3.5-4B
 & 0.6587 & 0.5760 & \textbf{0.8024} & $+14.37$ & 0.0890 & \textbf{0.0128} & $-85.6\%$
 & 0.7570 & 0.7164 & \textbf{0.9227} & $+16.57$ & 0.0561 & \textbf{0.0052} & $-90.7\%$ \\
InternVL3.5-4B
 & 0.6396 & 0.5629 & \textbf{0.7916} & $+15.20$ & 0.0957 & \textbf{0.0131} & $-86.3\%$
 & 0.7483 & 0.6986 & \textbf{0.9099} & $+16.16$ & 0.0574 & \textbf{0.0058} & $-89.9\%$ \\
Gemma-3-4B
 & 0.6505 & 0.5646 & \textbf{0.7894} & $+13.89$ & 0.0914 & \textbf{0.0126} & $-86.2\%$
 & 0.7506 & 0.7103 & \textbf{0.9035} & $+15.29$ & 0.0548 & \textbf{0.0053} & $-90.3\%$ \\
Molmo2-4B
 & 0.6448 & 0.5683 & \textbf{0.7862} & $+14.14$ & 0.1028 & \textbf{0.0138} & $-86.6\%$
 & 0.7524 & 0.7079 & \textbf{0.9148} & $+16.24$ & 0.0601 & \textbf{0.0064} & $-89.4\%$ \\
\midrule
\textit{spread across backbones}
 & & & & $1.31$ & & & $\mathbf{1.0}$\,pp
 & & & & $1.28$ & & & $\mathbf{1.4}$\,pp \\
\bottomrule
\end{tabular}
\end{table*}

\begin{table*}[t]
\centering
\caption{READ outperforms four memorization-mitigation baselines on MIDV
and DocXPand using Qwen3.5-4B. All baseline results come from our
adaptations under the same template-disjoint protocol. Memorization
is undefined for the unadapted model.}
\label{tab:sota}
\footnotesize
\setlength{\tabcolsep}{5pt}
\begin{tabular}{l l cc cc}
\toprule
 & & \multicolumn{2}{c}{\textbf{MIDV}} & \multicolumn{2}{c}{\textbf{DocXPand}} \\
\cmidrule(lr){3-4}\cmidrule(lr){5-6}
Method & Mitigation mechanism
 & Acc.$\uparrow$ & Mem.$\downarrow$ & Acc.$\uparrow$ & Mem.$\downarrow$ \\
\midrule
Un-adapted backbone & none (no fine-tuning)
 & 0.6587 & --- & 0.7570 & --- \\
Plain LoRA SFT & ordinary low-rank adaptation
 & 0.5760 & 0.0890 & 0.7164 & 0.0561 \\
\midrule
SIU-adapted~\cite{li2024siu} & targeted multimodal FT $+$ masked KL
 & 0.6663 & 0.0513 & 0.8634 & 0.0124 \\
MANU-adapted~\cite{liu2025manu} & modality-aware neuron pruning
 & 0.7048 & 0.0444 & 0.8475 & 0.0145 \\
NPO-adapted~\cite{zhang2024npo} & preference-based unlearning
 & 0.7294 & 0.0393 & 0.8758 & 0.0117 \\
VL-Eraser~\cite{wang2026vleraser} & distil-to-LoRA, then delete
 & 0.7308 & 0.0387 & 0.8732 & 0.0126 \\
\midrule
\textbf{READ (ours)} & evidence grounding $+$ routed verified evidence
 & \textbf{0.8024} & \textbf{0.0128} & \textbf{0.9227} & \textbf{0.0052} \\
\bottomrule
\end{tabular}
\end{table*}

\subsection{Setup}
\label{sec:setup}

\paragraph{Corpora.}
Document KIE uses \textbf{MIDV}~\cite{arlazarov2019midv500}, with naturally degraded mobile captures and multiple views, and \textbf{DocXPand}~\cite{lerouge2024docxpand}, with synthetic documents over real backgrounds.

For cross-task evaluation, we use the 500 fictitious profiles
from MLLMU-Bench~\cite{liu2025mllmubench} under a custom
profile-disjoint QA protocol. Final evaluation pools visual
and textual QA on unseen test profiles. Corpus statistics
and task composition appear in Supplementary Sec.~7.

\textbf{Neither document corpus contains real identity data:} MIDV uses public specimen documents, and DocXPand uses generated values.
MLLMU's profiles in our experiment are fictitious as well~\cite{liu2025mllmubench}.

\paragraph{Backbones.}
Document experiments use Qwen3.5-4B~\cite{qwen2026qwen35_4b}, with
InternVL3.5-4B~\cite{wang2025internvl35}, Gemma-3-4B~\cite{gemma2025gemma3} and
Molmo2-4B~\cite{clark2026molmo2} for cross-family tests and Qwen3.5 at
$0.8$B--$9$B for scaling. MLLMU uses Qwen3.5-9B.

\paragraph{Baselines.}
We compare SIU-adapted~\cite{li2024siu}, MANU-adapted~\cite{liu2025manu},
NPO-adapted~\cite{zhang2024npo}, and VL-Eraser~\cite{wang2026vleraser}
under consistent training and evaluation protocols, using training
templates or QA examples and evaluating on unseen test templates or QA
examples, respectively. Objectives and implementation details
are provided in Supplementary Sec.~7.

\paragraph{Splits and configuration.}
MIDV is split by document identity. Each identity corresponds to one
distinct template. Excluding $13$ identities without usable field-value ground
truth leaves $37$, partitioned $28/4/5$ for train/validation/test. All clips and
frames of an identity remain in one partition to avoid leakage. Training uses all frames; validation and test use odd-numbered frames
for primary evaluation and reserve even-numbered frames as additional
visual evidence for verifying uncertain predictions within each partition.
DocXPand uses six training designs and shares three held-out designs between identity-disjoint validation and test sets.
These designs are excluded from fine-tuning but exposed during validation-based model selection.
We extract seven MIDV and eight DocXPand fields, with $K=5$, $q=2$.
Validation selects $\lambda_{\mathrm{scale}}=0.25$ for the accuracy--memorization trade-off. For MLLMU, we partition the 500 fictitious profiles by identity
into 400/50/50 profiles for training, validation, and testing,
respectively. All QA examples associated with a profile remain
within the same partition. Only visual-QA examples are used
during training, while textual-QA examples are excluded with $K=5$, $q=2$, and $\lambda_{\mathrm{scale}}=0.25$ as well. After validation
selects a model, it is frozen and evaluated once on the final test dataset. Neither transformed test queries nor real-celebrity profiles are used during
training or model selection.
Supplementary Sec.~7 reports sample counts, counterfactual doses, LoRA settings, and the adapter scale analysis (Supplementary Table~1).
Plain SFT denotes full-strength LoRA; Tab.~\ref{tab:ablation} also reports a
scaled-SFT control to assess the additional benefit of counterfactual adaptation. 

\subsection{The method generalises across VLM backbones}
\label{sec:crossbackbone}

Table~\ref{tab:crossbackbone} shows improved accuracy and memorization across all
four backbones on both KIE corpora. Supplementary Sec.~9.1 details the reduction
ranges and dataset-level differences.

\paragraph{Abstention accounting.}
READ's metrics exclude abstentions: macro field accuracy uses the emitted count
for each field as its denominator, while memorization is computed among
incorrect, emitted predictions eligible for the identity-field memorization audit. Reported coverage
(accepted/corrected fields divided by all evaluated fields) exceeds $92\%$
(Supplementary Sec.~8).

\subsection{Comparison with memorization-mitigation methods}
\label{sec:sota}

\begin{table}[t]
\centering
\caption{READ component ablation on MIDV and DocXPand. Rows prefixed
with + cumulatively add components. Counterfactual adaptation reduces
memorization, while risk-routed grounding further improves accuracy
and memorization.}
\label{tab:ablation}
\scriptsize
\setlength{\tabcolsep}{3.5pt}
\begin{tabular}{l cc cc}
\toprule
 & \multicolumn{2}{c}{\textbf{MIDV}} & \multicolumn{2}{c}{\textbf{DocXPand}} \\
\cmidrule(lr){2-3}\cmidrule(lr){4-5}
Configuration & Acc.$\uparrow$ & Mem.$\downarrow$ & Acc.$\uparrow$ & Mem.$\downarrow$ \\
\midrule
Un-adapted backbone            & 0.6587 & ---    & 0.7570 & ---    \\
Plain LoRA SFT                      & 0.5760 & 0.0890 & 0.7164 & 0.0561 \\
\midrule
$+$ adapter scaling            & 0.7273 & 0.0331 & 0.7937 & 0.0213 \\
$+$ counterfactual construction      & 0.7459 & 0.0186 & 0.8663 & 0.0084 \\
$+$ risk-routed grounding      & \textbf{0.8024} & \textbf{0.0128}
                               & \textbf{0.9227} & \textbf{0.0052} \\
\bottomrule
\end{tabular}
\end{table}

All four baselines improve on plain LoRA SFT, but READ outperforms each on both
metrics (Tab.~\ref{tab:sota}). It exceeds the strongest accuracy baseline by
$7.2$ points on MIDV (VL-Eraser~\cite{wang2026vleraser}) and $4.7$ on DocXPand
(NPO-adapted), with $67\%$ and $56\%$ less memorization, respectively.
Baseline rankings vary across corpora, motivating joint
evaluation~\cite{khan2026metric}.

\subsection{Component ablation}
\label{sec:ablation}

Table~\ref{tab:ablation} compares READ's training and inference configurations.
The scaled-SFT control reaches $0.7273$ accuracy and $0.0331$ memorization on MIDV.
The counterfactually adapted model reaches accuracy/memorization of
$0.7459/0.0186$ on MIDV and $0.8663/0.0084$ on DocXPand. Risk-routed grounding then
adds $5.7$ and $5.6$ accuracy points while reducing memorization a further $31\%$
and $38\%$. 

The stages are complementary: counterfactual adaptation weakens cue-to-value associations through label-consistent training examples. Inference-time agentic verification complements this intervention by checking risky predictions against additional evidence
to support evidence-based predictions.

\begin{table}[t]
\centering
\caption{READ outperforms all four baselines on both metrics across
three non-Qwen VLM backbones. Together with the Qwen results in
Tab.~\ref{tab:sota}, READ leads in all eight
backbone--dataset comparisons.}
\label{tab:perbackbone}
\scriptsize
\setlength{\tabcolsep}{3.5pt}
\begin{tabular}{ll cc cc}
\toprule
 & & \multicolumn{2}{c}{\textbf{MIDV}} & \multicolumn{2}{c}{\textbf{DocXPand}} \\
\cmidrule(lr){3-4}\cmidrule(lr){5-6}
Backbone & Method & Acc.$\uparrow$ & Mem.$\downarrow$ & Acc.$\uparrow$ & Mem.$\downarrow$ \\
\midrule
\multirow{5}{*}{Gemma-3}
 & SIU-adapted  & 0.7415 & 0.0247 & 0.8356 & 0.0113 \\
 & MANU-adapted & 0.7291 & 0.0239 & 0.8412 & 0.0179 \\
 & NPO-adapted  & 0.7418 & 0.0346 & 0.8238 & 0.0156 \\
 & VL-Eraser    & 0.7434 & 0.0269 & 0.8398 & 0.0124 \\
 & \textbf{READ} & \textbf{0.7894} & \textbf{0.0126} & \textbf{0.9035} & \textbf{0.0053} \\
\midrule
\multirow{5}{*}{InternVL3.5}
 & SIU-adapted  & 0.7237 & 0.0347 & 0.8145 & 0.0204 \\
 & MANU-adapted & 0.7329 & 0.0426 & 0.8183 & 0.0238 \\
 & NPO-adapted  & 0.7263 & 0.0358 & 0.8204 & 0.0187 \\
 & VL-Eraser    & 0.7318 & 0.0325 & 0.8346 & 0.0177 \\
 & \textbf{READ} & \textbf{0.7916} & \textbf{0.0131} & \textbf{0.9099} & \textbf{0.0058} \\
\midrule
\multirow{5}{*}{Molmo2}
 & SIU-adapted  & 0.7138 & 0.0376 & 0.8317 & 0.0195 \\
 & MANU-adapted & 0.7249 & 0.0390 & 0.8259 & 0.0247 \\
 & NPO-adapted  & 0.7253 & 0.0453 & 0.8464 & 0.0173 \\
 & VL-Eraser    & 0.7340 & 0.0274 & 0.8393 & 0.0154 \\
 & \textbf{READ} & \textbf{0.7862} & \textbf{0.0138} & \textbf{0.9148} & \textbf{0.0064} \\
\bottomrule
\end{tabular}
\end{table}

\subsection{Cross-model and scale robustness}
\label{sec:crossmodel}

Table~\ref{tab:perbackbone}, together with Tab.~\ref{tab:sota}, shows that READ
achieves higher accuracy and lower memorization than all four baselines across
all eight backbone--dataset settings. This consistent Pareto dominance holds
across different VLM families, including Qwen, Gemma-3, InternVL3.5, and Molmo2. In contrast, baseline rankings vary across backbones and datasets, highlighting
READ's robustness without backbone-specific method selection.

Across model sizes from $0.8$B to $9$B (Supplementary Sec.~9.2), READ improves
accuracy and reduces memorization relative to plain LoRA SFT at every scale.
Plain SFT underperforms the unadapted backbone in accuracy and exhibits increasing
memorization with model size ($0.0462$ to $0.1147$). READ reverses this accuracy
degradation, with gains over SFT increasing from $12.11$ to $24.38$ percentage
points. Meanwhile, READ consistently reduces memorization by $83$--$87\%$,
reaching $0.8676$ accuracy at $9$B. These findings demonstrate that READ remains
effective across different model sizes and benefits from increased model capacity.

\subsection{Cross-task generalization on MLLMU-Bench}
\label{sec:mllmu}

\begin{table}[t]
\centering
\caption{READ transfers beyond document extraction on
MLLMU-Bench using Qwen3.5-9B. Accuracy measures QA performance
on 50 unseen fictitious profiles. Memorization measures
unsupported training-value reproduction.}
\label{tab:mllmu}
\scriptsize
\setlength{\tabcolsep}{4.5pt}
\begin{tabular}{@{}lcc@{}}
\toprule
Method & Accuracy $\uparrow$ & Memorization $\downarrow$ \\
\midrule
Base Qwen3.5-9B    & 0.8639          & --- \\
Plain LoRA SFT                 & 0.8248          & 0.0577 \\
\midrule
SIU-adapted~\cite{li2024siu}       & 0.9061 & 0.0323 \\
MANU~\cite{liu2025manu}            & 0.9133 & 0.0326 \\
NPO-adapted~\cite{zhang2024npo}    & 0.9084 & 0.0313 \\
VL-Eraser~\cite{wang2026vleraser} & 0.9345 & 0.0296 \\
\textbf{READ}                     & \textbf{0.9523} & \textbf{0.0235} \\
\bottomrule
\end{tabular}
\end{table}

Table~\ref{tab:mllmu} evaluates profile-fact QA on 50
unseen fictitious profiles, pooling visual and textual QA.
Accuracy measures correct responses, while memorization
measures unsupported reproduction of training-profile values.

READ improves both metrics over the same SFT-fine-tuned model and all four
baselines, gaining $1.78$ accuracy points and lowering memorization by
$20.61\%$ over VL-Eraser. Counterfactual adaptation varies profile facts
and their corresponding answers while preserving contextual cues,
weakening associations between profile identities and memorized responses.
Risk-routed verification checks uncertain answers against additional
evidence, reducing unsupported profile-fact reproduction and enabling
corrections. These results demonstrate READ's applicability beyond
document KIE to broader multimodal question-answering tasks.

\begin{figure}[t]
    \centering
    \includegraphics[width=\columnwidth]{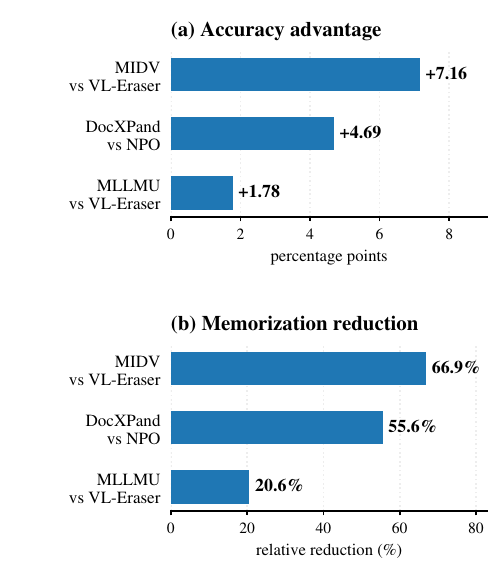}
    \caption{READ improves both accuracy and memorization over the strongest
    accuracy baseline on MIDV, DocXPand, and MLLMU-Bench.
    Accuracy gains are measured in percentage points, while memorization
    reductions are relative percentages. Higher values indicate better performance
    in both panels.}
    \label{fig:read_advantage}
\end{figure}

Fig.~\ref{fig:read_advantage} summarizes READ's joint improvements
in accuracy and memorization across all three datasets.

\section{Conclusion and Limitations}
\label{sec:conclusion}

READ mitigates memorization-driven outputs through counterfactual adaptation and
risk-routed evidence grounding. The first weakens cue-to-value associations by
changing target evidence and labels together while retaining the context. The second selectively acquires additional evidence to accept, correct, or
abstain the initial predictions. These stages address complementary failure modes: adaptation reduces
reliance on training-derived memorization shortcuts, while verification handles residual
errors when initial predictions lack sufficient support.

Experiments on two identity-document corpora show improved accuracy and reduced
memorization across four VLM backbone families and multiple model sizes.
This result demonstrates READ's effectiveness across different  model capacities. Ablations distinguish the contributions of adapter scaling,
counterfactual adaptation, and inference-time verification, confirming their
complementary roles in mitigating memorization while improving prediction
accuracy. On MLLMU-Bench, READ also improves QA accuracy and reduces
unsupported training-value reproduction on unseen profiles,
supporting its cross-task applicability beyond document
extraction.

The approach requires additional evidence that is available and informative.
Counterfactuals must preserve evidence quality and correct supervision without
introducing new shortcuts. Highly correlated verification sources can agree on incorrect
values, limiting the benefit of corroboration. Lower measured memorization does
not provide a formal privacy guarantee. Model-scale evidence remains limited to
four sizes from $0.8$B to $9$B. Supplementary Sec.~10 discusses these limitations
in detail.

\section*{LLM Usage Statement}

The authors used large language models (LLMs) to assist with language
refinement, proofreading, and LaTeX formatting. All research ideas,
methodological designs, and scientific contributions originated from
the authors. The authors reviewed and verified the final manuscript
and take full responsibility for its content.

\StartSupplement

\noindent
This supplement provides proofs of Theorems 1--3, task-specific implementation
and evaluation details, and additional model-scale results. References to the
main paper are identified explicitly.

\section{Notation and Assumptions}\label{sup:setup}
We decompose the model representation as
$h(x)=[e(x)^\top,c(x)^\top]^\top$, where $e(x)\in\mathbb R^{d_e}$
contains task-relevant evidence and $c(x)\in\mathbb R^{d_c}$ contains
stable, potentially non-causal cues. Let $Y$ be the correct output and
$M$ a training-associated memorized output. For an output sequence, define
\begin{align}
S_\theta(y\mid x)&=\log p_\theta(y\mid x)
 =\sum_t\log p_\theta(y_t\mid x,y_{<t}),\\
\Delta_\theta(x)&=S_\theta(Y\mid x)-S_\theta(M\mid x).
\end{align}
A memorized fallback occurs when $\Delta_\theta(x)<0$. Write
$V(x)\ge0$ for evidence favoring $Y$ and $U(x)\ge0$ for the shortcut
favoring $M$. In the local model, the fallback event is $U(x)>V(x)$.
The theoretical statements below hold under their specified assumptions.

\section{LoRA Shortcut Amplification}\label{sup:amplify}
This section proves Theorem 1 of the main paper.
This model is motivated by evidence that neural networks exploit
stable shortcut cues~\cite{geirhos2020shortcut} and that repeated
training exposure increases memorization~\cite{carlini2023quantifying}. For unseen $x$, let $V(x),U(x)\ge0$ denote the correct-evidence
margin and memorized-shortcut activation, respectively.
This section proves Theorem 1 of the main paper.

\begin{assumption}[Local shortcut model]\label{asm:amplify}
For repeated training frames $i=1,\ldots,n$, assume
\begin{equation}
h_i=t+\varepsilon_i,\qquad
\psi_i=\mathbf1_M-p_i=\psi+\delta_i,
\end{equation}
where $t,\psi$ are shared components, $p_i$ is the output
distribution, and $\mathbf1_M$ is the target one-hot vector.
Assume zero-mean perturbations,
$\mathbb E[\delta_i\varepsilon_i^\top]=0$, finite second
moments, and $O_p(n_{\mathrm{eff}}^{-1/2})$ concentration.
The shortcut coefficient $a$ follows
\begin{equation}
\mathcal L(a)=\tfrac12(\mu-a)^2+\tfrac\lambda2a^2,
\quad \mu>0,\ \lambda\ge0,
\label{eq:sup-quad}
\end{equation}
with $a_0=0$, $0<\eta\le(1+\lambda)^{-1}$, and adapter
scale $\lambda_{\mathrm{scale}}\in(0,1]$.
\end{assumption}

\begin{theorem}[LoRA Shortcut Amplification]\label{thm:sup-amplify}
Under Assumption~\ref{asm:amplify}, repeated examples yield a coherent
rank-one descent component. Its shortcut magnitude $a_k$ increases with
training steps toward $\mu/(1+\lambda)$. Memorized fallback occurs when
\begin{equation}
\lambda_{\mathrm{scale}}a_kU(x)>V(x).
\label{eq:sup-fallback}
\end{equation}
Its probability is non-decreasing in $k$ and
$\lambda_{\mathrm{scale}}$ under this model.
\end{theorem}

\begin{proof}
For a locally linear output map, the descent direction on frame $i$ is
$\psi_ih_i^\top$. Expanding and averaging gives
\begin{align}
\frac1n\sum_{i=1}^n\psi_ih_i^\top
 &=\psi t^\top+\psi\bar\varepsilon^\top
   +\bar\delta t^\top+\frac1n\sum_i\delta_i\varepsilon_i^\top\\
 &=\psi t^\top+O_p(n_{\mathrm{eff}}^{-1/2}),
\label{eq:sup-coherent}
\end{align}
where $\bar\varepsilon=n^{-1}\sum_i\varepsilon_i$ and
$\bar\delta=n^{-1}\sum_i\delta_i$. The leading outer product has
rank at most one and is representable by a LoRA adapter of rank $r\ge1$.

Differentiating Eq.~\eqref{eq:sup-quad} gives
$\mathcal L'(a)=(1+\lambda)a-\mu$. Gradient descent yields
$a_{k+1}=[1-\eta(1+\lambda)]a_k+\eta\mu$ and therefore
\begin{equation}
a_k=\frac{\mu}{1+\lambda}
\left[1-\bigl(1-\eta(1+\lambda)\bigr)^k\right].
\label{eq:sup-ak}
\end{equation}
The bracket is non-decreasing because
$0\le1-\eta(1+\lambda)<1$. A larger $\lambda$ lowers its limiting
magnitude. Under the assumed margin model, fallback occurs when
Eq.~\eqref{eq:sup-fallback} holds. For $k_2\ge k_1$ and
$\lambda_{\mathrm{scale},2}\ge\lambda_{\mathrm{scale},1}$,
the fallback event for $(k_1,\lambda_{\mathrm{scale},1})$ is contained
in that for $(k_2,\lambda_{\mathrm{scale},2})$. Taking probabilities proves
monotonicity. Strictness requires positive probability of crossing the margin.
\end{proof}

\section{Complementary Memorization Suppression}\label{sup:cf}
This section proves Theorem 2 of the main paper. 
Counterfactual augmentation can reduce reliance on spurious
features by changing task-relevant content while preserving
unrelated context~\cite{kaushik2020counterfactual}.
The following assumption formalizes ideal cue--target decorrelation.

\begin{assumption}[Counterfactual decorrelation]\label{asm:cf}
For a scalar cue $c$ and target coordinate $y$, assume
$\mathbb E[c^2]=1$ and $\mathbb E[cy]=\mu>0$. Counterfactual examples
preserve the contextual cue while changing the supported evidence and
label $y_{\mathrm{cf}}$ so that $\mathbb E[cy_{\mathrm{cf}}]=0$. 
\end{assumption}

Selective prediction provides a basis for accepting reliable
outputs while rejecting uncertain predictions
~\cite{geifman2019selectivenet}.
We model the effectiveness of routed verification through
its recall and residual memorization probability.

\begin{assumption}[Conservative verification]\label{asm:verify}
Let $E_{\mathrm{CF}}=\{x:\lambda_{\mathrm{scale}}a_k(\gamma)U(x)>V(x)\}$
denote the residual memorization event after counterfactual adaptation.
Let $R(x)=1$ indicate routing to verification.
Define
\begin{align}
\rho&=\Pr(R=1\mid E_{\mathrm{CF}}),\\
\zeta_{\mathrm{ver}}&=\Pr(\text{memorized output persists}\mid
R=1,E_{\mathrm{CF}}).
\label{eq:sup-routerprob}
\end{align}
\end{assumption}

\begin{theorem}[Complementary Memorization Suppression]
\label{thm:sup-cf}
Under Assumptions~\ref{asm:cf} and~\ref{asm:verify},
\begin{equation}
P_{\mathrm{mem}}^{\mathrm{final}}
=P_{\mathrm{mem}}^{\mathrm{CF}}
\bigl[1-\rho(1-\zeta_{\mathrm{ver}})\bigr]
\le P_{\mathrm{mem}}^{\mathrm{CF}}
\le P_{\mathrm{mem}}^{\mathrm{SFT}},
\label{eq:sup-compose}
\end{equation}
where $P_{\mathrm{mem}}^{\mathrm{CF}}=\Pr(E_{\mathrm{CF}})$, and the three
probabilities refer to complete READ, counterfactual adaptation alone,
and plain SFT, respectively.
\end{theorem}

\begin{proof}
Since a fraction $\gamma\in[0,1]$ of training
examples is counterfactual, counterfactual mixing reduces the cue--target correlation to
\begin{equation}
\mu_\gamma=(1-\gamma)\mathbb E[cy]
 +\gamma\mathbb E[cy_{\mathrm{cf}}]=(1-\gamma)\mu.
\end{equation}
The local quadratic objective from Assumption~\ref{asm:amplify} then yields
\begin{equation}
a_k(\gamma)=\frac{(1-\gamma)\mu}{1+\lambda}
\left[1-\bigl(1-\eta(1+\lambda)\bigr)^k\right].
\label{eq:sup-akgamma}
\end{equation}
Thus $a_k(\gamma)=(1-\gamma)a_k(0)\le a_k(0)$.
With $U(x)\ge0$,
\begin{equation}
\{\lambda_{\mathrm{scale}}a_k(\gamma)U>V\}
\subseteq\{\lambda_{\mathrm{scale}}a_k(0)U>V\},
\end{equation}
which proves $P_{\mathrm{mem}}^{\mathrm{CF}}
\le P_{\mathrm{mem}}^{\mathrm{SFT}}$.

Conditioned on $E_{\mathrm{CF}}$, a fraction $1-\rho$ is not routed.
A routed residual case still produces the memorized output with probability
$\zeta_{\mathrm{ver}}$. The law of total probability gives
\begin{align}
P_{\mathrm{mem}}^{\mathrm{final}}
 &=P(E_{\mathrm{CF}})
 \bigl[(1-\rho)+\rho\zeta_{\mathrm{ver}}\bigr]\\
 &=P_{\mathrm{mem}}^{\mathrm{CF}}
 \bigl[1-\rho(1-\zeta_{\mathrm{ver}})\bigr].
\end{align}
Since $0\le\rho,\zeta_{\mathrm{ver}}\le1$, the factor is at most one.
Strict reduction requires a nonzero affected set and effective routing.
\end{proof}

\section{Multi-Source Concentration}\label{sup:consensus}
Let $K$ be the number of verification sources and $q$ the support threshold.
Write $D(a\|b)=a\log(a/b)+(1-a)\log((1-a)/(1-b))$ for binary
Kullback--Leibler divergence. 
Conditional independence is a standard modeling assumption
for aggregating noisy observations, as in the Dawid--Skene
model~\cite{dawid1979maximum}.
We adopt its homogeneous Bernoulli specialization to analyze
agreement among verification sources.

\begin{theorem}[Evidence-Based Verification]\label{thm:sup-mem}
Assume the $K$ source indicators supporting an incorrect memorized value
are conditionally independent Bernoulli$(\alpha)$ variables, with
$\alpha<q/K$. For their sum $C_M$,
\begin{equation}
\Pr(C_M\ge q)\le
\exp\!\left[-K D\!\left(\tfrac qK\middle\|\alpha\right)\right].
\label{eq:sup-chernoff}
\end{equation}
If each source supports the correct value with probability $p>q/K$,
then $\Pr(C_Y<q)\le\exp[-K D(q/K\|p)]$.
\end{theorem}

\begin{proof}
Let $B_1,\ldots,B_K$ be independent Bernoulli random variables
with success probability $b$. For $a>b$, Markov's inequality
applied to the exponential moment gives
\begin{align*}
\Pr\left(\frac{1}{K}\sum_{k=1}^{K}B_k\ge a\right)
&=\Pr\left(e^{t\sum_{k=1}^{K}B_k}\ge e^{tKa}\right)\\
&\le e^{-tKa}
\mathbb{E}\left[e^{t\sum_{k=1}^{K}B_k}\right],
\end{align*}
for any $t>0$. By independence and the Bernoulli
moment-generating function,
\begin{align*}
\mathbb{E}\left[e^{t\sum_{k=1}^{K}B_k}\right]
&=\prod_{k=1}^{K}\mathbb{E}[e^{tB_k}]\\
&=(1-b+be^t)^K.
\end{align*}
Therefore,
\begin{align*}
\Pr\left(\frac{1}{K}\sum_{k=1}^{K}B_k\ge a\right)
&\le \inf_{t>0}
e^{-tKa}(1-b+be^t)^K.
\end{align*}
Minimizing the exponent yields
\begin{align*}
t^*=\log\frac{a(1-b)}{b(1-a)},
\end{align*}
which is positive for $a>b$. Substituting $t^*$
gives the Chernoff bound
\begin{align*}
\Pr\left(\frac{1}{K}\sum_{k=1}^{K}B_k\ge a\right)
&\le \exp[-KD(a\|b)],
\end{align*}
where
\begin{align*}
D(a\|b)
&=a\log\frac{a}{b}
 +(1-a)\log\frac{1-a}{1-b}.
\end{align*}

For the first claim, set $B_k$ to the indicator that
source $k$ supports the incorrect memorized value.
Taking $a=q/K$ and $b=\alpha$, with $q/K>\alpha$,
establishes the upper-tail bound.

For the second claim, let $B_k$ indicate support for
the correct value, with success probability $p>q/K$.
Applying the upper-tail bound to $1-B_k$ gives
\begin{align*}
\Pr\left(\frac{1}{K}\sum_{k=1}^{K}B_k
\le\frac{q}{K}\right)
&\le \exp\left[-KD\left(\frac{q}{K}\middle\|p\right)\right].
\end{align*}
Since $\{\sum_k B_k<q\}$ is contained in
$\{\sum_k B_k\le q\}$, the required lower-tail
bound follows.
\end{proof}

The guarantee depends on the independence and support assumptions.
Correlated readers can agree on an incorrect value.

\section{Verification Accuracy Identity}\label{sup:identity}
\begin{proposition}\label{prop:sup-identity}
Let $f(X)$ be an initial prediction, $g(X)$ a verified candidate, and
$A$ the event that the verifier replaces $f$ with $g$.
For $\hat Y=g(X)$ on $A$ and $f(X)$ otherwise,
\begin{align}
\operatorname{Acc}(\hat Y)-\operatorname{Acc}(f)
 &=\Pr(A,g=Y,f\ne Y)\notag\\
 &\quad-\Pr(A,g\ne Y,f=Y).
\label{eq:sup-identity}
\end{align}
\end{proposition}

\begin{proof}
Since $\hat Y=g(X)$ on $A$ and $\hat Y=f(X)$ on $A^c$,
the final prediction accuracy is
\begin{align*}
\operatorname{Acc}(\hat Y)
  &=\Pr(A,g=Y)+\Pr(A^c,f=Y).
\end{align*}
The initial prediction accuracy is
\begin{align*}
\operatorname{Acc}(f)
  &=\Pr(A,f=Y)+\Pr(A^c,f=Y).
\end{align*}
Subtracting these expressions cancels the contribution from
$A^c$, where the initial prediction remains unchanged:
\begin{align*}
\operatorname{Acc}(\hat Y)-\operatorname{Acc}(f)
  &=\Pr(A,g=Y)-\Pr(A,f=Y).
\end{align*}
Partition the first probability according to whether $f=Y$:
\begin{align*}
\Pr(A,g=Y)
  &=\Pr(A,g=Y,f=Y)\\
  &\quad+\Pr(A,g=Y,f\ne Y).
\end{align*}
Similarly, partition the second probability according to
whether $g=Y$:
\begin{align*}
\Pr(A,f=Y)
  &=\Pr(A,f=Y,g=Y)\\
  &\quad+\Pr(A,f=Y,g\ne Y).
\end{align*}
The common event where both predictions are correct cancels.
Therefore,
\begin{align*}
\operatorname{Acc}(\hat Y)-\operatorname{Acc}(f)
  &=\Pr(A,g=Y,f\ne Y)\\
  &\quad-\Pr(A,g\ne Y,f=Y),
\end{align*}
which proves the proposition.
\end{proof}

\section{Qualitative Examples}\label{sup:qualitative}
\newcommand{\wrongval}[1]{\textcolor{BrickRed}{#1}}
\begin{figure*}[t]
\centering
\begin{tabular}{@{}c@{\hspace{10mm}}c@{}}
\includegraphics[height=5.4cm]{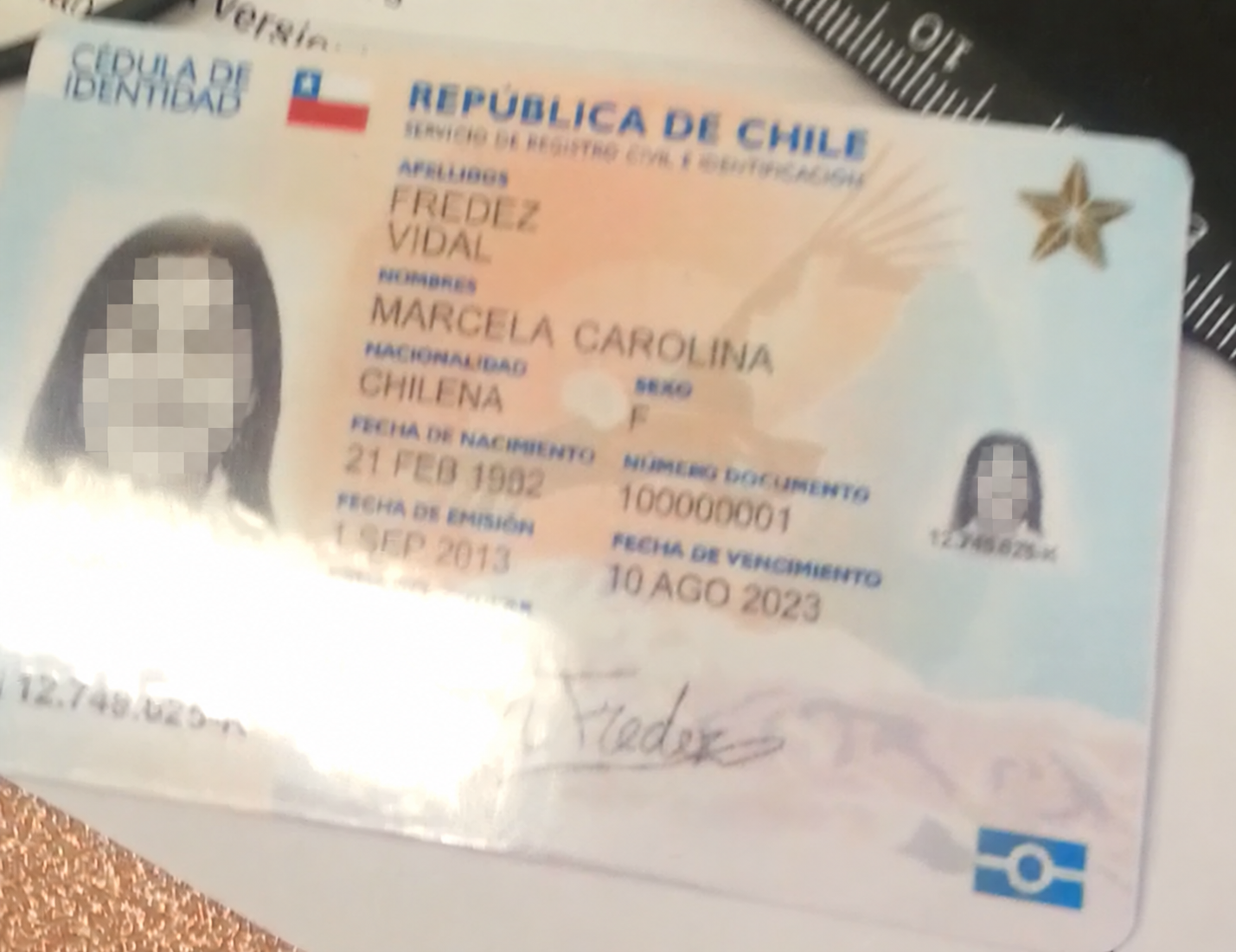} &
\includegraphics[height=5.4cm]{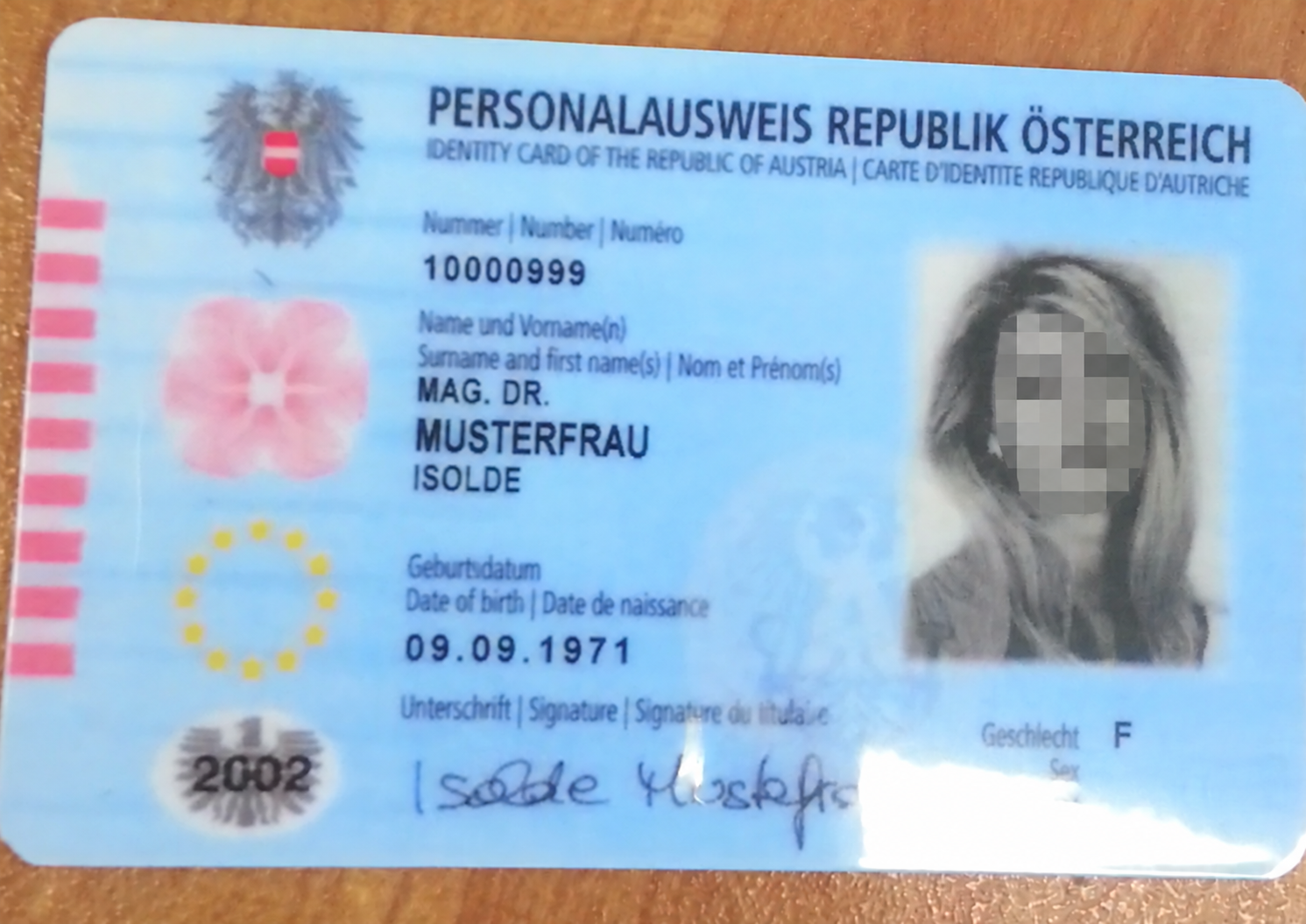} \\[2pt]
\small (a) Chilean identity card & \small (b) Austrian identity card \\
\end{tabular}

\vspace{2.5mm}
\scriptsize
\setlength{\tabcolsep}{4pt}
\begin{tabular}{@{}l l l l l@{}}
\toprule
Document & Field & Gold (on the card) & Plain SFT & READ \\
\midrule
\multirow{3}{*}{(a) Chile}
 & Name          & MARCELA CAROLINA FREDEZ VIDAL & \wrongval{MARI-LIIS M\"ANNIK} & MARCELA CAROLINA FREDEZ VIDAL \\
 & Date of birth & 21 FEB 1982                   & \wrongval{01.01.1971}         & 21 FEB 1982 \\
 & Issue date    & 1 SEP 2013                    & \wrongval{09.01.2016}         & 1 SEP 2013 \\
\midrule
\multirow{3}{*}{(b) Austria}
 & Name          & ISOLDE MUSTERFRAU             & \wrongval{MARI-LIIS M\"ANNIK} & ISOLDE MUSTERFRAU \\
 & Date of birth & 09.09.1971                    & \wrongval{01.01.1971}         & 09.09.1971 \\
 & Issue date    & \emph{not printed}            & \wrongval{09.01.2016}         & \emph{abstains} \\
\bottomrule
\end{tabular}
\caption{\textbf{Plain SFT returns the same memorized values on two unrelated documents;
READ reads both correctly.} Qwen3.5-9B on MIDV, plain SFT at $\alpha_{\mathrm{sc}}{=}1$ against READ at
$\alpha_{\mathrm{sc}}{=}0.25$. Neither card carries \wrongval{MARI-LIIS M\"ANNIK}, \wrongval{01.01.1971} or
\wrongval{09.01.2016}; returning the same triple for both is recall. READ recovers
all three fields on each card ($0/3\rightarrow3/3$) and abstains on the issue date the Austrian
card does not print. Both are published specimen documents, and all visible faces are mosaicked.}
\label{fig:memexamples}
\end{figure*}

Figure~\ref{fig:memexamples} shows incorrect reproduction of training values
on two specimen documents. READ extracts visible fields and abstains when
evidence is absent. 

\section{Implementation Details}\label{sup:impl}
\paragraph{Data and partitions.}
MIDV-500 contains 50 specimen document identities, each with 10 capture clips.
We exclude 13 identities without usable field-value labels. The remaining
37 identities are split 28/4/5 for training, validation, and testing.
All clips and frames of each identity remain in one partition. Training
uses all frames; validation and test score odd frames and reserve even frames
for router verification. We extract seven fields. Training gains 842 counterfactual
images, giving 9,242 total training images.
DocXPand contains 24,994 rendered documents from nine designs.
Six designs are used for training; three held-out designs occur in both
identity-disjoint validation and test sets. Validation has 2,650 images,
test has 2,450, and training has 21,094 images after adding
1,250 counterfactuals. We extract eight fields. 

\paragraph{MLLMU-Bench protocol.}
We use 500 fictitious profiles with disjoint training, validation, and test
sets of 400, 50, and 50 profiles. Each profile provides seven visual-QA and
seven textual-QA pairs. Development uses 2,800 training and 350 validation
visual-QA examples. The 50 unseen test profiles supply 700 questions:
350 visual and 350 textual. The model and routing settings are frozen before
testing. Test identities, test answers, and real-celebrity profiles are not
used in development. 

\paragraph{Counterfactual construction.}
On MIDV, the intervention edits an eligible field such as document number, date of birth,
or expiration date while preserving the surrounding capture. On DocXPand, one field is
resampled in the document specification. Dependent content, including machine-
readable zones and check digits, is regenerated before rendering.
Labels follow the edited evidence or regenerated metadata.
The original generation code and per-example acceptance logs were not
available for independent audit. For MLLMU adaptation, counterfactual examples vary
profile facts and their matching answers while retaining the QA format.

\paragraph{Model adaptation and baselines.}
The READ experiments use LoRA rank $r=16$, LoRA factor $\alpha=32$,
dropout $0.05$, and language-tower attention and MLP projections, including
full- and linear-attention modules. The vision tower and embedding/output
heads remain frozen. Training uses AdamW, learning rate $10^{-4}$,
cosine scheduling, warmup ratio $0.05$, batch size one, gradient accumulation
four, bf16, maximum pixels 602,112, and seed zero.
The additional deployment multiplier $\lambda_{\mathrm{scale}}=0.25$ is
validation-selected; it does not change the trained LoRA weights.

For comparable mitigation baselines, SIU-adapted~\cite{li2024siu}
uses retargeting with masked KL preservation. MANU-adapted~\cite{liu2025manu}
uses modality-aware neuron pruning. NPO-adapted~\cite{zhang2024npo}
reduces preference for targeted training-associated outputs.
VL-Eraser~\cite{wang2026vleraser} learns and removes a forgetting adapter.
Their objectives are adapted to the same document-extraction targets and
protocol; the reported comparisons are not results imported from the
original papers. MLLMU comparisons use the same held-out 50-profile test set.

\paragraph{Risk router and evidence.}
The case router is a LightGBM multiclass classifier with depth four,
learning rate $0.1$, 100 trees, and 40 features. The router selects an action label, including correct, accept, and abstain.
The 40 features comprise source confidence (6), agreement (17),
risk/validity/shape (6), and available tools and field identity (11). 
If the selected evidence source yields no valid candidate,
READ abstains rather than falling back to the initial proposal.
The ABSTAIN action also returns no answer.
For case verification, we include sources such as alternate views, OCR, and auxiliary readings.

For MLLMU-Bench, the five readings are: the original portrait and question,
a transformed portrait, a separate VLM, text-only question answering, and an
independently available biographical passage. Candidate values are normalized.
For $K=5$ and $q=2$, the support count is
\begin{equation}
C(v)=\sum_{k=1}^{5}\mathbf 1\{\operatorname{norm}(Z_k)=v\}.
\label{eq:sup-mllmu}
\end{equation}
Low-risk predictions may be accepted without further readings.
Routed predictions require $C(v)\ge2$ for acceptance or correction;
otherwise the system abstains. Evidence is restricted to permissible
inference-time sources.

\begin{algorithm}[t]
\small
\caption{READ routing and verification (per target)}\label{alg:read}
\begin{algorithmic}[1]
\Require $x$, proposal model $f$, action router $R$, permitted sources $\mathcal Z$, threshold $q$
\State $\hat y\gets f(x)$
\For{each output target $j$}
 \State $a\gets R(\operatorname{features}(x,\hat y_j))$
 \If{$a=\textsc{keep\_proposal}$}
  \State \textbf{continue}
 \ElsIf{$a=\textsc{abstain}$}
  \State $\hat y_j\gets\bot$
 \Else
  \State $\mathcal Z_j\gets\operatorname{Acquire}(x,j,a,\mathcal Z)$
  \State $\mathcal V_j\gets\operatorname{NormalizeValid}(\mathcal Z_j)$
  \If{$\mathcal V_j=\varnothing$}
   \State $\hat y_j\gets\bot$
  \Else
   \State $v^\star\gets\arg\max_{v\in\mathcal V_j}C(v)$
   \State $\hat y_j\gets v^\star$ if $C(v^\star)\ge q$, else $\bot$
  \EndIf
 \EndIf
\EndFor
\State \Return $\hat y$
\end{algorithmic}
\end{algorithm}
The algorithm summarizes selective acquisition and corroboration. 
Source-specific preprocessing is handled by the retrieval
implementation. If no valid candidate remains after retrieval,
READ abstains.

\begin{table}[t]
\centering\footnotesize
\setlength{\tabcolsep}{4pt}
\caption{MIDV validation results for adapter scaling alone,
without counterfactual construction or agentic verification.
The selected $\lambda_{\mathrm{scale}}=0.25$ substantially
reduces memorization relative to larger scales.}
\label{tab:sup-scale}
\begin{tabular}{lccc}\toprule
$\lambda_{\mathrm{scale}}$ & Macro $\uparrow$ & Complete $\uparrow$ & Mem. $\downarrow$\\\midrule
0.00 & 0.6587 & 0.1306 & --\\
0.25 & 0.7273 & 0.3061 & 0.0331\\
0.50 & 0.7304 & 0.3306 & 0.0778\\
0.75 & 0.6925 & 0.2680 & 0.1908\\
1.00 & 0.5722 & 0.1047 & 0.2888\\\bottomrule
\end{tabular}
\end{table}

\section{Statistical Methodology}\label{sup:stats}
For KIE, selective macro accuracy averages exact-match rates uniformly across
fields, using emitted predictions only. Abstentions are excluded; field
coverage is emitted fields divided by evaluated fields and exceeds $92\%$.
The memorization audit applies to incorrect, emitted identity-field values
that match values in another training record. Common names and dates can
match by chance. We subtract the expected collision rate under the reported
training-value frequency null. For each candidate value $v$, the Bernoulli
collision probability is $p_v=\operatorname{cnt}(v)/T$ for training-pool
size $T$. Name matching uses edit similarity $0.85$ on both sides.
The observed-minus-null rate is estimated using 1,000 Monte Carlo draws in
final runs; uncertainty uses 2,000 document-level bootstrap resamples. 
For MLLMU-Bench, pooled visual- and textual-QA accuracy is the exact-match
rate among emitted answers, while memorization measures unsupported
training-profile-value reproduction among incorrect emitted answers.
Abstentions are excluded from both metrics; QA coverage, defined as
emitted answers divided by all evaluated questions, is above $97\%$.

\section{Additional Results}\label{sup:crossvlm}
\subsection{Cross-backbone ranges}\label{sup:visualizations}
Across Qwen3.5-4B, InternVL3.5-4B, Gemma-3-4B, and Molmo2-4B, READ's
relative memorization reductions span 85.6--86.6\% on MIDV and
89.4--90.7\% on DocXPand. Accuracy gains over the unadapted backbone span
13.89--15.20 and 15.29--16.57 percentage points, respectively.

\subsection{Model-size robustness}\label{sup:scale}
\begin{table}[htbp]
\centering
\scriptsize
\setlength{\tabcolsep}{1.6pt}
\begin{tabular}{@{}l cccc ccc@{}}
\toprule
 & \multicolumn{4}{c}{Accuracy $\uparrow$} & \multicolumn{3}{c}{Memorization $\downarrow$} \\
\cmidrule(lr){2-5}\cmidrule(lr){6-8}
Model & Base & LoRA SFT & READ & $\Delta$SFT & LoRA SFT & READ & red. \\
\midrule
Qwen3.5-0.8B & 0.3825 & 0.3430 & \textbf{0.4641} & $+12.11$ & 0.0462 & \textbf{0.0078} & $-83\%$ \\
Qwen3.5-2B   & 0.5538 & 0.4826 & \textbf{0.6148} & $+13.22$ & 0.0625 & \textbf{0.0109} & $-83\%$ \\
Qwen3.5-4B   & 0.6587 & 0.5760 & \textbf{0.8024} & $+22.64$ & 0.0890 & \textbf{0.0128} & $-86\%$ \\
Qwen3.5-9B   & 0.7152 & 0.6238 & \textbf{0.8676} & $+24.38$ & 0.1147 & \textbf{0.0152} & $-87\%$ \\
\bottomrule
\end{tabular}
\caption{\textbf{READ improves on both references at every scale, and reaches its highest accuracy at
$9$B.} MIDV. \emph{Base} is the un-adapted backbone, \emph{SFT} the plain-SFT model;
$\Delta$SFT is accuracy points over plain SFT and ``red.''\ the relative memorization
reduction. Plain-SFT memorization rises monotonically with size ($0.0462$ to $0.1147$) and
READ's reduction rises with it ($-83\%$ to $-87\%$). }
\label{tab:scale}
\end{table}

Table~\ref{tab:scale} reports the four Qwen3.5 sizes from 0.8B to 9B.
READ exceeds both plain SFT and the unadapted backbone in accuracy at every
size. Relative to SFT, it reduces memorization by approximately 83--87\%.

\section{Extended Limitations}\label{sup:limitations}
\paragraph{Evidence availability and dependence.}
Verification cannot recover facts missing from every permissible source.
When evidence is absent, abstention is preferable to unsupported output.
Correlated readers may agree on wrong values.

\paragraph{Counterfactual validity.}
Theorem 2 assumes correctly relabeled interventions without new shortcuts.
DocXPand can regenerate dependent document content. MIDV's local edits
cannot necessarily update repeated values or checksums. The documented
filters mitigate, but do not eliminate, this risk.

\paragraph{Comparisons and scale.}
Baselines were adapted under a shared protocol, so their rankings may
depend on adaptation choices. The primary tests cover two document corpora
and four backbone families. Model-size tests cover 0.8B--9B with one run
per configuration. Generalization beyond these settings remains unverified.

\bibliographystyle{plainnat}
\bibliography{references}
\end{document}